\documentclass[10pt,journal]{IEEEtran}
\usepackage{graphicx}
\usepackage{booktabs}
\usepackage{array}
\usepackage{multirow}
\usepackage{tabularx}
\usepackage{cite}
\usepackage{xcolor}
\usepackage{url}
\usepackage{balance}

\usepackage{amssymb}
\usepackage{amsmath}
\newcommand{\cmark}{$\checkmark$}
\newcommand{\xmark}{$\times$}
\newcommand{\pmark}{$\triangle$}

\usepackage{booktabs}
\usepackage{tabularx}
\usepackage{array}
\usepackage{makecell}
\usepackage{amssymb}
\usepackage{graphicx}

\newcolumntype{L}[1]{>{\raggedright\arraybackslash}p{#1}}
\newcolumntype{C}[1]{>{\centering\arraybackslash}p{#1}}

\title{Tokens in Orbit: Collaborative Large AI Inference across Space, Aerial, and Ground Networks}

\author{Zifan~Sha,~\IEEEmembership{Member,~IEEE}, Changle~Li,~\IEEEmembership{Senior Member,~IEEE}, Mahdi~Boloursaz~Mashhadi,~\IEEEmembership{Senior Member,~IEEE}, Kaibin~Huang,~\IEEEmembership{Fellow,~IEEE}, and Rahim~Tafazolli,~\IEEEmembership{Fellow,~IEEE}

\thanks{Zifan Sha and Changle Li (corresponding author) are with the State Key Laboratory of Integrated Services Networks, Xidian University, China; Mahdi~Boloursaz~Mashhadi and Rahim~Tafazolli are with the 5GIC \& 6GIC, Institute of Communication Systems (ICS), University of Surrey, U.K; Kaibin Huang is with the University of Hong Kong, Hong Kong. 

}

\thanks{ChatGPT was used in this paper for writing support and polishing, as well as for Generating Visual Content.
}

}
\begin{document}
\maketitle

\begin{abstract}
Large AI models are drastically reshaping human lives, but their surging inference demand is rapidly straining the existing ground-centric network-cloud infrastructure. Meanwhile, satellite systems are evolving from communication relays into regenerative sensing, computing, and intelligence platforms. This article introduces \textit{space computing} as a collaborative large AI inference infrastructure, where satellite orbital data centers not only process space-generated data, but also support \textit{earth AI workloads}. We present SAGE-SD (Space-Air-Ground Elastic Speculative Decoding), a new framework that orchestrates terrestrial clouds, aerial/edge nodes, and compute-enabled satellites for  collaborative AI inference. SAGE-SD places lightweight token drafting close to ground users, while using orbital platforms as \textit{delayed but valuable verification, expert}, and cache resources. It further integrates task profiling, orbit/link prediction, adaptive partitioning, in-orbit verification, and feedback-driven policy update. Evaluations show the effectiveness of SAGE-SD to increase Token Throughput (TT) for large AI inference tasks, and reduce Time-to-First-Token (TTFT) and Time-Per-Output-Token (TPOT) metrics compared with baselines. Finally, we discuss enabling technologies and open challenges toward future integrated orbital, aerial, and terrestrial intelligence.
\end{abstract}


\section{Introduction}

Satellite networks are becoming an essential component of future 6G networks. Beyond global coverage and emergency connectivity, they are expected to provide broadband access and mobility management, as well as data-driven intelligence and real-time Earth observation. However, satellite systems still face long control delays, intermittent visibility, dynamic topology, and frequent space-ground association changes. SAGIN designs with age-of-information awareness further indicate that timely service delivery requires the joint use of satellite, aerial, and terrestrial nodes \cite{lang2026aoi}. Meanwhile, the conventional \textit{``sense in space and compute on the ground''} paradigm is becoming inefficient. This requires massive spaceborne data to be transmitted through bandwidth-limited feeder links and processed in terrestrial data centers, causing delayed response. Satellite-terrestrial edge computing with distributed on-orbit sparse coding and neural feature compression has shown that onboard processing can reduce downlink communication load and improve information timeliness \cite{liao2026routing}. Existing studies have also investigated satellite microservice deployment, energy-aware service placement, and decentralized satellite learning under dynamic topology and limited onboard resources \cite{yang2025brain}. 

\textit{Space Computing} extends this trend by allowing satellites to evolve further into active platforms not only for communication and sensing, but also for computing, and intelligence. While, most of the existing research focus on computing for space-generated data or general satellite edge services, a more forward-looking opportunity is to use orbital platforms as part of the future AI infrastructure for large AI model inference, including \textit{partial offloading of Earth AI workloads to space} when terrestrial cloud or edge resources are insufficient. Space computing is specifically timely with the recent uptake of Large AI Models (LAMs) as it leads to surging energy costs incurred by numerous inference calls to them across the world. The abundance of solar energy to be harvested in space provides an ample opportunity to cope with this challenge. Crucially, the significant computation time with state-of-the-art LAM and Multimodal Large Language Models (MLLMs) makes it feasible to afford the additional communication latency incurred by offloading to space due to the long distance wave propagation delay.In other words, while the propagation delay and intermittent link effects are significant in orbital environments, but emerging long inference tasks with LAMs and MLLMs can be computationally intensive to a extent that justifies space-air-ground collaboration.

Nevertheless, directly importing terrestrial edge-cloud inference schemes into satellite systems is insufficient. Space-air-ground collaborative inference must jointly consider satellite visibility windows, propagation delays, and feeder-link congestion, as well as onboard energy and thermal constraints. These constraints make conventional task offloading inefficient, and requires development of new space-air-ground collaborative inference schemes based on the internal workings of state-of-the-art LAM/MLLM inference, including transformer and token-based computing and communication \cite{ToCom}, KV-cache sharing \cite{M5}, speculative decoding with token-level pipelining \cite{M1}, \cite{pipesd2026}, and distributed
mixture of experts execution \cite{M3}, \cite{spacemoe2026}.

In this article, we introduce space computing as a collaborative inference framework for large AI models across orbital, aerial, and terrestrial networks. We aim to answer the following questions: 1) How to collaboratively integrate orbital, aerial, and terrestrial computing resources for efficient large AI model inference? 2) What are the key potential opportunities and challenges of leveraging space computing for large AI model inference? Moreover, we propose SAGE-SD, a space-air-ground elastic collaborative inference framework with speculative decoding. Instead of offloading an entire task to orbit, SAGE-SD decides which inference stage should run locally, at the terrestrial cloud, at aerial/edge nodes, or in orbit according to task urgency, satellite link visibility and energy constraints, as well as token level requirements like token generation confidence and expected verification benefit. The main contributions of this article are summarized as follows.

\begin{itemize}
    \item We present \textit{SAGE-SD, a collaborative inference framework that extends speculative decoding for autoregressive model inference beyond the terrestrial edge-cloud systems to space-air-ground networks}, enabling terrestrial devices, aerial/edge nodes, cloud data centers, and compute-enabled satellites to jointly support both space-generated as well as Earth AI workloads.
    
    \item We design \textit{a space-assisted speculative decoding scheme} that integrates task profiling, orbit/link prediction, adaptive inference partitioning, in-orbit verification, and feedback-driven policy update.
    
    \item We We demonstrate effectiveness of SAGE-SD by conducting comprehensive system-level performance evaluations, and quantify its advantages in terms of Time-to-First-Token (TTFT), Time-Per-Output-Token (TPOT) and Token Throughput (TT) compared with representative terrestrial-only, satellite-only, split-inference, and distributed expert inference baselines.
\end{itemize}

The remainder of this article is organized as follows. Section II reviews the related work. Section III introduces the proposed SAGE-SD framework. Section IV presents performance evaluation results. Section V discusses enabling technologies and open challenges. Finally, Section VI concludes this article.

\section{Related Work}

A detailed comparison of representative related studies is summarized in Table~\ref{tab:related_work}, and categorized as follows.

\subsection{Satellite Edge Computing and In-Orbit Processing}

Satellite edge computing moves computation closer to spaceborne sensors, reducing dependence on ground data centers. Routing for edge computing in satellite-terrestrial networks enables tasks to be processed onboard, routed across satellites, or offloaded to ground stations \cite{liao2026routing}. Microservice deployment further decomposes complex applications into service function chains and places them over satellites under dynamic topology and heterogeneous resources \cite{duan2025microservice}. Finally, energy-aware service function chain placement enables efficient deployment of satellite services considering orbital battery variations \cite{chen2026satsfc}.

\subsection{Spaceborne Data Compression and Intelligence Timeliness}

Another line of work aims at reducing the downlink communication bottleneck of intelligence on massive spaceborne data. Neural feature compression extracts compressed task-relevant representations that preserve prediction performance while reducing the communication cost \cite{furutanpey2025fool}. Distributed sparse coding demonstrates timely space situational awareness through onboard compression and cooperative orchestration over LEO satellite networks \cite{liu2026sparse}. Age-optimal transport improves the freshness of aggregated satellite information under bottleneck links \cite{liu2026age}. These studies establish effectiveness of communicating compressed task-relevant representations rather than raw data for space computing.

\begin{table*}[t]
\caption{Comparison of Representative Studies Related to Space-Air-Ground Collaborative Large AI Model Inference}
\label{tab:related_work}
\centering
\scriptsize
\setlength{\tabcolsep}{1.6pt}
\renewcommand{\arraystretch}{1.18}

\resizebox{\textwidth}{!}{
\begin{tabular}{
L{0.8cm}
L{1.95cm}
L{3.15cm}
C{1.05cm}
C{1.05cm}
C{1.05cm}
C{1.05cm}
C{1.10cm}
C{1.15cm}
}
\toprule
\makecell[c]{Ref.}
& \makecell[c]{Category}
& \makecell[c]{Main focus}
& \makecell[c]{Orbit\\compute}
& \makecell[c]{SAGIN\\collab.}
& \makecell[c]{Earth AI\\offload}
& \makecell[c]{Large AI\\infer.}
& \makecell[c]{Token/\\feature\\orches.}
& \makecell[c]{Energy/\\topology\\aware} \\
\midrule

\cite{lang2026aoi}
& AoI-aware SAGIN
& HAP-assisted handover and freshness optimization
& \xmark
& \cmark
& \xmark
& \xmark
& \xmark
& \cmark \\

\cite{liao2026routing}
& Satellite-terrestrial edge computing
& Multi-hop routing and satellite-ground task processing
& \cmark
& \pmark
& \pmark
& \xmark
& \xmark
& \pmark \\

\cite{yang2025brain}
& Space computing power networks
& Energy-efficient decentralized satellite learning
& \cmark
& \xmark
& \xmark
& \pmark
& \xmark
& \cmark \\

\cite{pipesd2026}
& Edge-cloud collaborative inference
& Token-batch speculative inference in terrestrial edge-cloud systems
& \xmark
& \xmark
& \cmark
& \cmark
& \cmark
& \xmark \\

\cite{spacemoe2026}
& On-orbit large model inference
& Distributed MoE inference over satellite networks
& \cmark
& \xmark
& \pmark
& \cmark
& \cmark
& \cmark \\

\cite{duan2025microservice}
& Satellite edge service placement
& Microservice and SFC deployment over satellites
& \cmark
& \xmark
& \pmark
& \xmark
& \xmark
& \cmark \\

\cite{chen2026satsfc}
& Energy-aware satellite services
& SFC placement under battery-varying LEO networks
& \cmark
& \xmark
& \pmark
& \xmark
& \xmark
& \cmark \\

\cite{furutanpey2025fool}
& Onboard feature compression
& Neural feature compression for orbital edge computing
& \cmark
& \xmark
& \xmark
& \xmark
& \cmark
& \pmark \\

\cite{liu2026sparse}
& Distributed space analytics
& Sparse coding for space situational awareness
& \cmark
& \xmark
& \xmark
& \xmark
& \cmark
& \cmark \\

\cite{liu2026age}
& Timely satellite transport
& Age-optimal rate control in clustered satellite systems
& \pmark
& \xmark
& \xmark
& \xmark
& \xmark
& \pmark \\

\cite{ji2024dynamic}
& LEO mobility management
& Space-ground management under user and satellite mobility
& \xmark
& \pmark
& \xmark
& \xmark
& \xmark
& \cmark \\

\textbf{SAGE-SD}
& \textbf{Space-air-ground collaborative inference}
& \textbf{Speculative large-model inference with adaptive orbital verification}
& \cmark
& \cmark
& \cmark
& \cmark
& \cmark
& \cmark \\

\bottomrule
\end{tabular}
}

\vspace{1mm}
\parbox{\textwidth}{
\raggedright
\footnotesize
\emph{Note:} \cmark, \pmark, and \xmark denote explicitly supported,
partially supported, and not the main focus, respectively.
}
\end{table*}

\subsection{Space-Air-Ground Offloading and Dynamic Orchestration}

Space-air-ground integrated networks provide a natural substrate for collaborative inference because computation, communication, and sensing resources are distributed across terrestrial devices, UAVs, HAPs, satellites, and cloud data centers. Joint task offloading and trajectory optimization studies show that UAVs can process part of the workload and delegate the remaining tasks to LEO satellites \cite{ji2024dynamic}. Multi-layer NTN sensing and offloading further demonstrates the benefit of coordinating satellite and UAV resources for mission-critical target tracking. Mobility management and AoI-aware optimization reveal that orchestration decisions should adapt to satellite movement, user distribution, and service freshness \cite{lang2026aoi}. 

\subsection{Satellite Collaborative Large AI Model Inference}


There are very limited works on satellite-assisted large AI model inference. SpaceMoE recently proposed distributed mixture-of-experts inference in satellite networks, where experts are placed and selected according to orbital topology, battery degradation, and thermal limits \cite{spacemoe2026}. While SpaceMoE provides space-assisted expert-level distributed inference, the proposed SAGE-SD framework provides space-air-ground collaboration through token-level speculative inference. Different from SpaceMoE, SAGE-SD extends speculative decoding to space-air-ground networks and treats orbital satellites as verification, and cache resources for both space-generated and Earth AI workloads.

\begin{figure*}[t]
\centering
\includegraphics[width=0.97\textwidth]{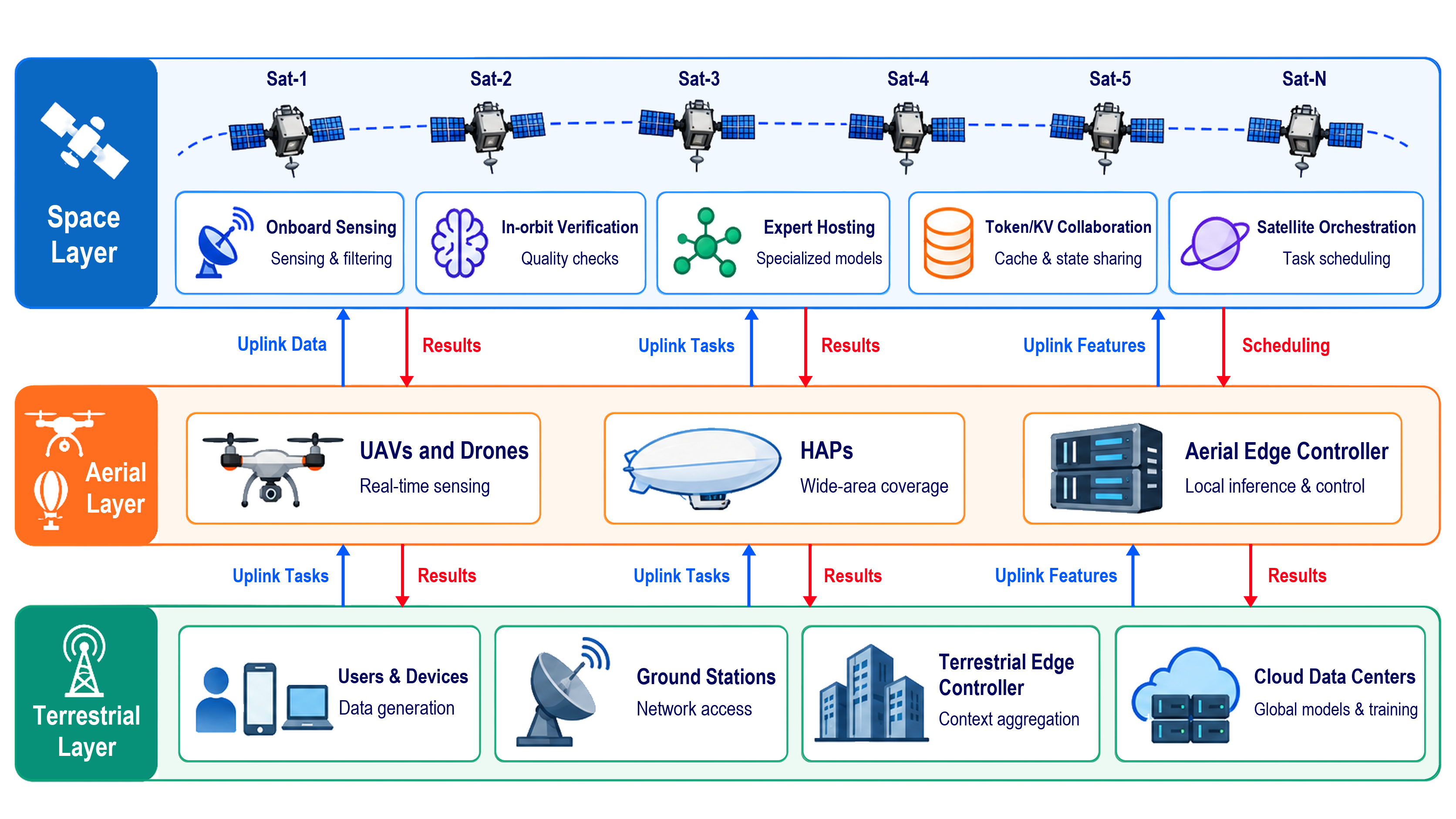}
\caption{SAGE-SD framework for space-air-ground collaborative large AI model inference.}
\label{fig:architecture}
\end{figure*}

\section{SAGE-SD: Architecture and Mechanism}

This section presents the proposed Space-Air-Ground Elastic Speculative Decoding (SAGE-SD) framework and its inference mechanism, showing how space, aerial, and terrestrial resources are jointly orchestrated for large AI model inference.

\subsection{Space-Air-Ground Collaborative Inference Architecture}

The key idea of SAGE-SD is to extend speculative decoding from terrestrial edge-cloud systems to space-air-ground networks. Instead of moving a complete inference task to a single node, SAGE-SD decomposes inference into multiple functional stages, including prompt collection, draft generation, state compression, target verification, and cache reuse. These stages are then mapped to terrestrial, aerial, and orbital resource layers according to task requirements and network conditions, as shown in Fig.~\ref{fig:architecture}. Lightweight drafting stays near users because sequential token
generation is latency-sensitive and can run efficiently on
terrestrial or aerial edge devices. In contrast, the larger
target model is invoked in orbit only when available orbital
computing and solar-energy resources make parallel batch
verification sufficiently beneficial to outweigh the additional
space-ground communication delay; otherwise, verification
remains on the ground.

The terrestrial layer includes users, mobile devices, ground stations, cloud data centers, as well as a terrestrial
edge controller. Users and mobile devices collect prompts, sensing data, and service requests, while performing lightweight privacy filtering, context extraction, local caching, and short-response generation. The terrestrial edge controller maintain local task queues, user context, security policies, and lightweight draft models. Ground stations serve as access gateways between terrestrial networks and satellite systems, supporting feeder-link transmission, routing, authentication, and service-level negotiation. Cloud data centers maintain large-scale training, as well as global model registries, model versioning, calibration datasets, and heavy fallback execution when orbital or aerial resources are unavailable.

The aerial layer includes UAVs, drones, high-altitude platforms (HAPs), as well as an aerial edge controller. This layer provides an intermediate communication and inference substrate between terrestrial users and orbital platforms. UAVs and drones can collect mission-specific sensing data and perform local preprocessing close to disaster areas, maritime regions, or transportation corridors. HAPs provide wide-area intelligence coverage, while the aerial edge controller supports, intermediate feature compression/fusion, KV-cache sharing/reuse between tasks and users, as well as partial computing
for draft token generation. In SAGE-SD, the aerial layer is particularly suitable for compressing intermediate representations, running lightweight draft models, and deciding whether an orbital verification request should be carried out.

The space layer consists of compute-enabled LEO, MEO, or GEO satellites equipped with onboard accelerated AI hardware, cache storage, regenerative payloads, and inter-satellite links. These satellites can perform onboard target-model verification, MoE routing, and KV-cache sharing. Inter-satellite links allow cached representations and inference-control information to be exchanged among satellites, enabling distributed inference under dynamic orbital topology. For example, a visible LEO satellite may receive compressed draft tokens from an aerial edge node, forward selected hidden states to another expert-hosting satellite, and return verified tokens or structured decisions through the most reliable gateway path.

\subsection{Hybrid rule/RL-based control and scheduling}

SAGE-SD uses the task profile together with three logical state maps as the observation space of its inference scheduler. The \emph{task state map} characterizes the service demand, including modality, expected output length, latency tolerance, privacy level, and required reasoning quality. The \emph{communication state map} describes whether an orbital verification opportunity is currently usable by tracking satellite visibility, propagation delay, feeder-link load, gateway availability, inter-satellite routes, and outage risk. The \emph{resource state map} indicates whether candidate terrestrial, aerial, and orbital nodes can sustain the requested inference workload by recording compute queues, memory and cache availability, battery level, thermal margin, and hosted model components. The scheduler also tracks decoding-related information, such as draft-token confidence, predicted token acceptance rate, KV-cache reuse, and token backlog, because satellite visibility alone does not imply a beneficial inference opportunity. A visible satellite may be energy-constrained, a stable link may still be congested, or orbital verification may provide little gain when the expected token acceptance rate is low. 

Based on these observations, the scheduler adopts a \textit{hybrid rule-based and learning-based policy}: rule-based constraints first eliminate infeasible or unsafe decisions, such as selecting a satellite whose remaining visibility window is shorter than the expected verification time, assigning computation to a thermally constrained node, or transmitting privacy-sensitive states over an untrusted route; an Reinforcement Learning (RL)-based policy then selects the token drafting/verification nodes, transmission route, task/model partition, speculative token-batch size, confidence threshold, compression level, and KV-cache reuse. The policy can be trained to balance end-to-end latency, inference quality, energy consumption, communication cost and completion probability before a task deadline, or a combination of these goals. The measured token acceptance rate, execution delay, energy cost, and route stability are fed back after each inference round to refine subsequent decisions under changing orbital conditions.

The framework follows a utility-driven orchestration policy rather than a generic offloading rule. For each inference request, the scheduler seeks to maximize a configurable system utility that jointly reflects end-to-end latency, energy consumption, spectrum and feeder-link occupancy, inference quality, service reliability, information freshness, and task completion probability. The relative importance of these objectives can be adjusted according to the application: emergency services may prioritize deadline satisfaction and reliability, while delay-tolerant workloads may emphasize energy saving or communication overhead. Privacy requirements, remaining visibility time, memory capacity, battery level, and payload thermal headroom are treated as hard feasibility constraints. Once the onboard accelerator approaches its safe operating temperature, thermal-control actions such as compute throttling, duty cycling, or task shedding make further orbital verification infeasible. The resulting policy therefore invokes orbital resources only when their predicted contribution to the multi-objective utility exceeds the corresponding communication and resource costs, enabling SAGE-SD to adapt its decisions across space-generated and Earth-generated workloads under changing space-air-ground conditions.

\begin{figure*}[t]
\centering
\includegraphics[width=0.97\textwidth]{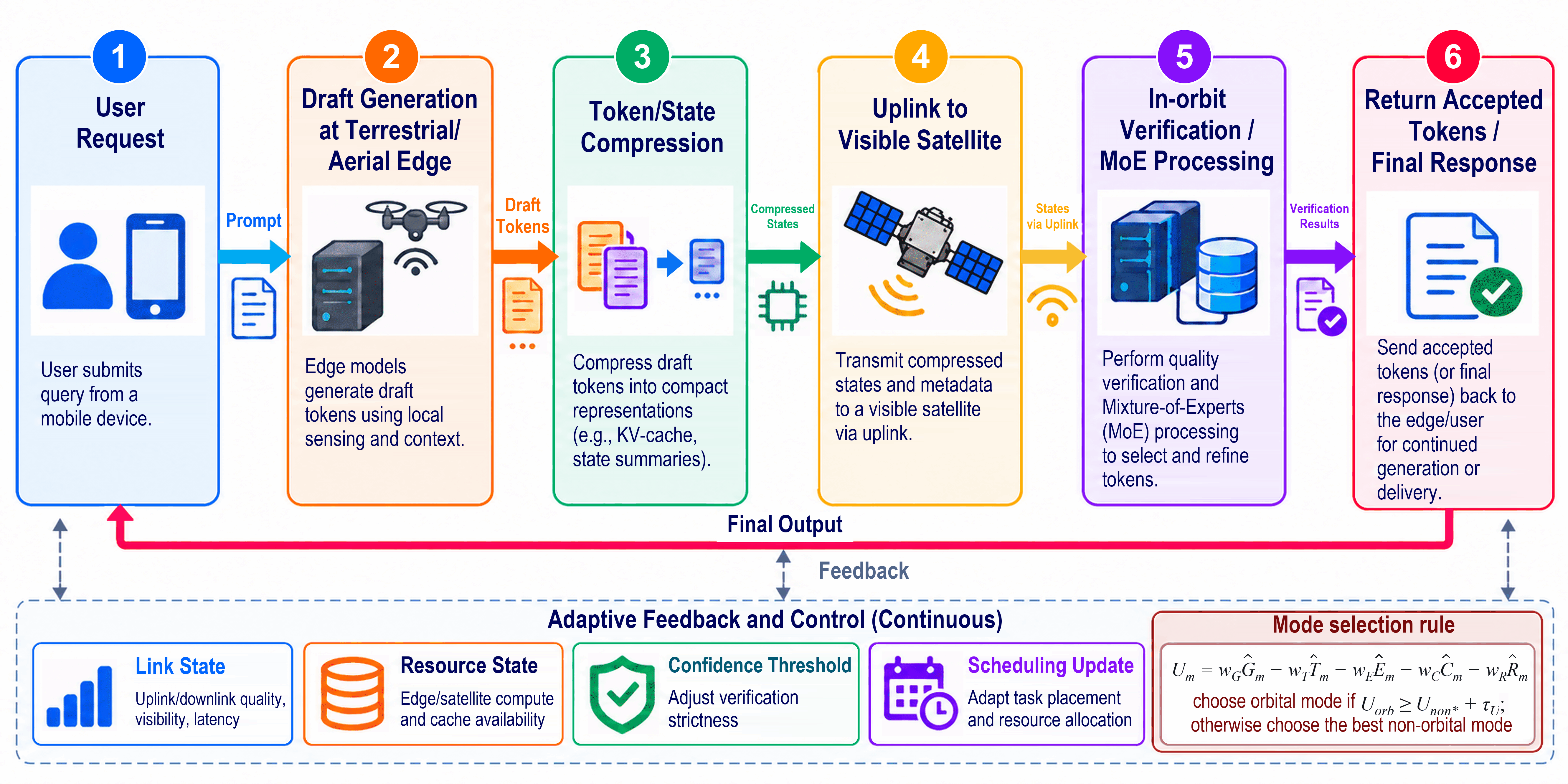}
\caption{Workflow of the proposed space-assisted speculative decoding mechanism.}
\label{fig:workflow}
\end{figure*}

\subsection{Space-assisted Speculative Decoding Scheme}

Speculative decoding accelerates autoregressive inference through a draft-and-verify process. A lightweight model autoregressively generates a batch of candidate tokens, which a larger target model verifies in parallel. Accepted tokens are retained, while rejected ones are sent back to the lightweight model for correction, thereby reducing costly target-model executions without changing the output quality.

Fig.~\ref{fig:workflow} shows how SAGE-SD extends this process across orbital, aerial, and terrestrial networks. Terrestrial or aerial nodes generate draft-token batches, while a compute-enabled satellite or cloud node performs verification. SAGE-SD jointly determines the drafting and verification locations, token-batch size, transmitted inference states, and whether orbital verification is beneficial under current link, visibility, resource, and energy conditions. The workflow comprises six stages and a feedback-driven adaptation loop.

\textbf{Task Profiling:} The task profiling module converts a user request into a structured inference profile. It identifies the service modality, expected output length, privacy level, latency tolerance, and required reasoning quality. The output length is treated as a task requirement rather than a scheduling action. When it is not explicitly specified by the user or application, SAGE-SD predicts it from the prompt length, modality, task complexity, and requested response granularity, and uses the estimate as an input to subsequent scheduling. A short text request, a long multimodal question, and an emergency monitoring task may lead to different execution paths. The profiling result is synchronized with the resource state map, so that the controller can distinguish latency-sensitive tasks, privacy-sensitive tasks, and compute-intensive tasks before making offloading decisions.

\textbf{Orbit and Link Prediction:} The orbit and link prediction module estimates satellite visibility, propagation delay, feeder-link congestion, gateway availability, and inter-satellite routes. This module is essential because an orbital node with sufficient computation may still be unsuitable if the visibility window is short or the feeder link is congested. Therefore, SAGE-SD does not only determine whether a satellite can compute, but also whether it can receive, verify, and return inference states within the task deadline.

\textbf{Inference Partitioning and Scheduling:}
The inference partitioning and scheduling module selects among
local inference, terrestrial cloud verification, aerial drafting,
orbital verification, distributed expert invocation, and hybrid
execution. As illustrated by the mode selection rule in Fig.~\ref{fig:workflow},
each candidate execution mode $m$ is assigned a utility $U_m$
that balances the expected inference gain against predicted
latency, energy consumption, and communication cost. The inference gain depends on the expected output length
and draft-token acceptance rate, while the utility weights reflect
service priorities. Orbital verification is considered only when
the remaining satellite visibility accommodates uplink transmission,
verification, and result return, and all memory, energy, thermal,
and reliability constraints are satisfied. The controller selects
orbital verification only if its utility exceeds that of the best
feasible non-orbital mode by a prescribed margin $\tau_U$;
otherwise, it selects the highest-utility non-orbital mode.

\textbf{Token Pipeline and Compression:} The token pipeline and
compression module prepares compact inference states for
uplink transmission. Rather than repeatedly sending full hidden
or KV states, SAGE-SD can apply low-bit quantization, state
sparsification, and incremental KV updates to transmit only
inference-relevant information. The compression level is jointly
adapted to link conditions and draft confidence. When confidence
drops and fallback is triggered, compact correction states are
prioritized while local or aerial drafting continues, avoiding a
burst of full-state retransmissions. Draft generation, compression,
uplink transmission, and target verification are further pipelined
to hide the per-batch propagation delay.

\textbf{In-Orbit Verification/Expert Execution:} The in-orbit verification and expert execution module performs the selected orbital-side operation. If speculative decoding is used, the orbital node verifies the received draft tokens with a stronger target model and returns accepted tokens or corrected tokens. If MoE-style execution is selected, the orbital node invokes the corresponding experts and returns expert outputs or fused hidden states. The experts are distinct learned MoE submodels rather than identical replicas, and up to 4 selected experts can be executed in parallel on different expert-hosting satellites for each inference request. If cache reuse is available, the satellite retrieves KV-cache segments or semantic states to reduce repeated computation. Therefore, orbital platforms act as delayed but valuable inference collaborators rather than passive communication relays.

\textbf{Adaptive Return and Policy Update:} The adaptive return and policy update module delivers accepted tokens and verification results to users. If orbital verification is no longer beneficial or the decoding conditions change, the controller adaptation loop is activated. It updates the transmission route, verification threshold, execution-mode preference, compression level, KV-cache reuse and refresh rules, and energy budget. These updates guide subsequent inference requests, allowing SAGE-SD to adapt to satellite mobility, intermittent connectivity, and resource fluctuations.

The scheme introduces three technical principles. First, communication and computation are jointly scheduled at token granularity via Token Communication \cite{ToCom}. Second, orbital verification is space-assisted, meaning that token confidence, expected acceptance ratio, visibility duration, link quality, and queue state are jointly considered. Third, control and scheduling is adaptive rather than static. When a satellite enters eclipse, suffers from high thermal load, loses a stable route, or becomes overloaded, SAGE-SD reduces orbital invocation, switch to terrestrial verification, repartition AI model splits across the space-air-ground, refresh cache placement, or use a smaller local model with graceful quality degradation.

\section{Performance Evaluation}

This section evaluates SAGE-SD at system level to demonstrate the latency and token-throughput benefits of space-air-ground inference collaboration. We consider seven schemes: ground-only cloud inference, onboard-only satellite inference, ground-edge split inference, satellite relay offloading, SpaceMoE-style distributed expert inference \cite{spacemoe2026}, PipeSD-style terrestrial edge-cloud speculative decoding \cite{pipesd2026}, and the proposed SAGE-SD. Metrics include TTFT, TPOT, and TT. Inference requests are sampled from GSM8K prompts, with generated output lengths controlled for fair system-level comparisons. The target and draft models are Llama-2-7B and TinyLlama-1.1B, respectively, using FP16 inference with an eight-token speculative batch. Computation times are modeled as effective per-token latencies for heterogeneous AI accelerators rather than measured device performance. We consider embedded GPU-class terrestrial and aerial edge nodes, power-constrained orbital AI accelerators, and data-center GPUs for cloud execution. Their respective draft/target latencies are set to 4.2/21.8, 6.5/30.7, 8.4/24.6, and 2.1/14.9 ms per token. We consider a LEO constellation of 72 satellites in six orbital planes at 600 km altitude and 53-degree inclination, with a minimum elevation angle of 20 degrees. The per-link satellite propagation delay is 20 ms, with an additional 40 ms for gateway processing and orbital routing, while the feeder-link and inter-satellite-link rates are 200 Mbps and 1 Gbps, respectively.

\subsection{Exp. 1: TTFT and TPOT under Long-Output Inference}

\begin{figure}[t]
\centering
\includegraphics[width=0.98\columnwidth]{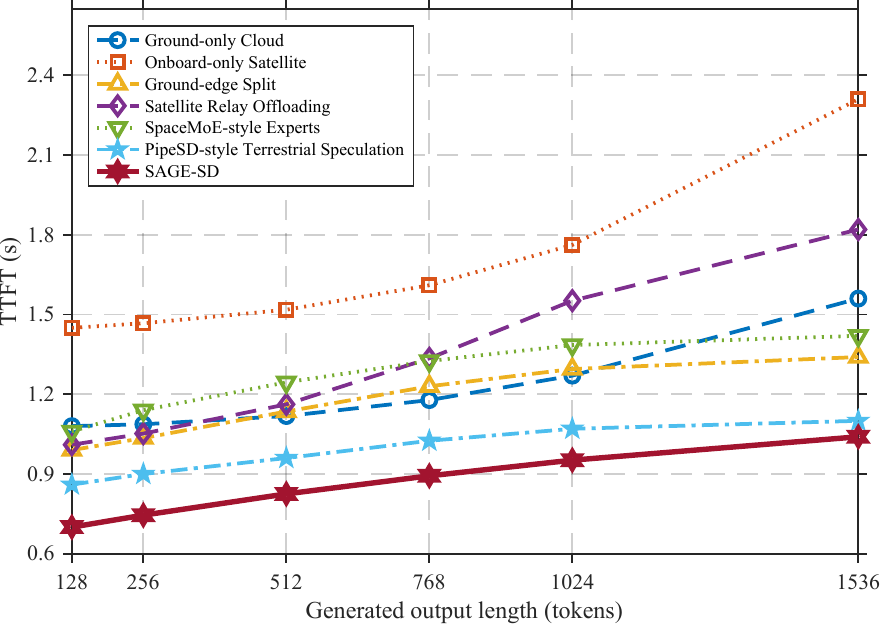}
\caption{TTFT versus generated output length.}
\label{fig:ttft}
\end{figure}

Experiment 1 varies the generated output length from 128 to 1536 tokens, with the predicted length guiding KV-cache reservation and placement. As shown in Fig.~\ref{fig:ttft}, TTFT at 128 tokens reflects the setup overhead of each scheme: remote initialization for cloud inference (1.08 s), constrained orbital computing for onboard-only inference (1.45 s), cross-tier coordination for ground-edge split inference (0.99 s), orbital access establishment for relay offloading (1.01 s), and expert dispatch for SpaceMoE (1.06 s). PipeSD reduces TTFT to 0.86 s through local drafting, while SAGE-SD further reduces it to 0.70 s by selecting feasible verification paths and overlapping state preparation with other setup operations. As the output length increases, cloud TTFT rises to 1.56 s owing to larger resource reservations, and onboard-only TTFT reaches 2.31 s because of increased orbital memory pressure. Ground-edge split inference levels off at 1.34 s, reflecting its largely fixed setup overhead. Relay offloading exhibits a nonlinear increase to 1.82 s as more state information is transferred, whereas SpaceMoE and PipeSD increase more gradually, reaching 1.42 s and 1.10 s, respectively. These results highlight the growing contribution of coordination and resource reservation to startup latency as the anticipated output length increases.

\begin{figure}[t]
\centering
\includegraphics[width=0.98\columnwidth]{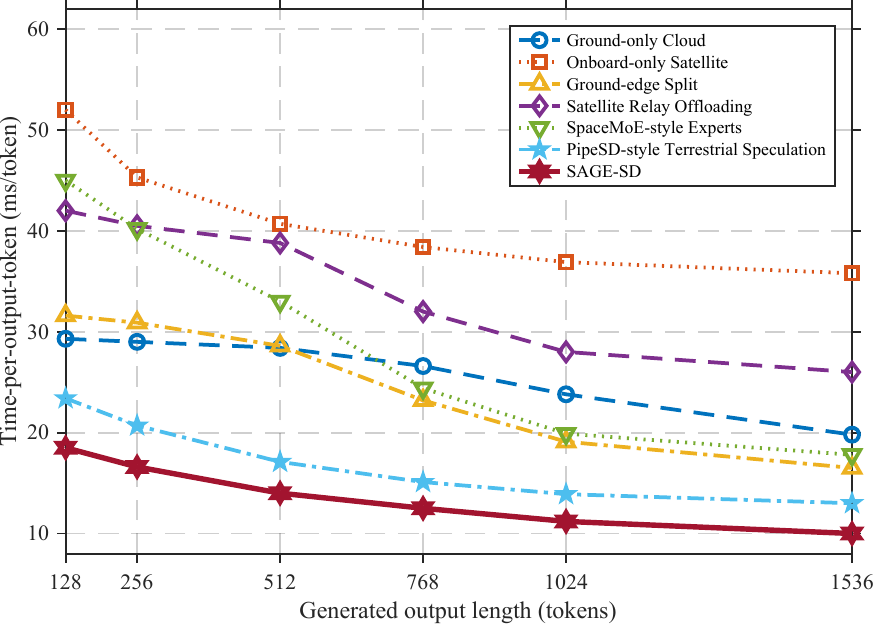}
\caption{TPOT versus generated output length.}
\label{fig:tpot}
\end{figure}

Fig.~\ref{fig:tpot} shows declining TPOT as longer streams amortize overheads, with distinct bottlenecks. Cloud falls from 29.3 to 19.8 ms/token through sustained utilization; onboard-only drops rapidly from 52.0 to 35.8 ms/token before saturating against limited orbital compute. Ground-edge split falls from 31.6 to 16.5 ms/token as cross-tier costs are amortized, overtaking cloud; relay decreases from 42.0 to 26.0 ms/token but remains communication-bound. SpaceMoE falls from 45.0 to 17.8 ms/token as parallel experts compensate for dispatch overhead, overtaking relay; PipeSD falls from 23.4 to 13.0 ms/token as speculative gains saturate under terrestrial verification. These crossovers indicate that collaborative execution becomes more beneficial as longer outputs amortize communication and coordination costs, although residual bottlenecks limit its gains. SAGE-SD declines from 18.5 to 10.0 ms/token through nearby drafting, compressed incremental states, and overlapped orbital verification, reverting to non-orbital execution when satellite round trips cannot be amortized. At 1536 tokens, its TPOT savings reach 49.5\%, 61.5\%, 43.8\%, and 23.1\% over cloud, relay, SpaceMoE, and PipeSD. Despite a 5.5\% TTFT advantage over PipeSD, SAGE-SD reduces $T_{\mathrm{resp}}=\mathrm{TTFT}+N_{\mathrm{out}}\times\mathrm{TPOT}$ from 21.07 to 16.40 s (22.2\% lower). This highlights the growing importance of sustained decoding efficiency and joint optimization of computation placement and communication for long-output inference.

\subsection{Exp. 2: Token Throughput under Thermal Constraints}

Experiment 2 considers a continuously backlogged workload with 32 concurrent requests, each generating 512 tokens, and eight visible compute-enabled satellites. Completed requests are immediately replaced; 32 therefore denotes concurrency, not the total served. Aggregate TT counts user-delivered tokens, excluding rejected drafts, divided by the same 120-s observation window for every scheme. Normalized payload thermal utilization spans 40\%--100\% of its safe thermal budget. Below 80\%, its load-coupled increase reflects higher accelerator activity, not heating at fixed load; throttling, duty cycling, and task shedding begin at 80\%.

\begin{figure}[t]
\centering
\includegraphics[width=0.98\columnwidth]{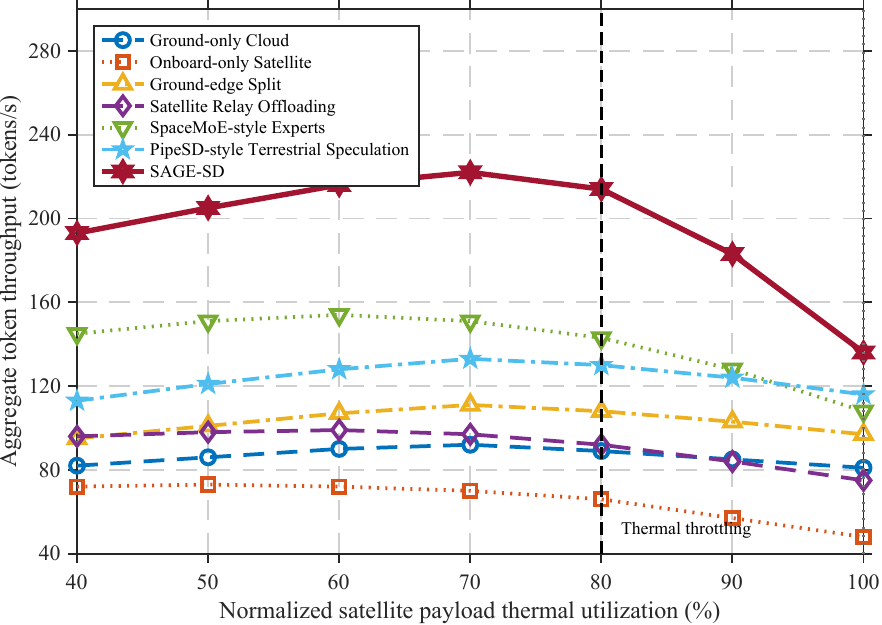}
\caption{Aggregate TT versus normalized satellite payload thermal utilization.}
\label{fig:throughput}
\end{figure}

At 40\%, Fig.~\ref{fig:throughput} shows onboard-only (72 tokens/s) constrained by orbital computation, cloud (82 tokens/s) by remote processing, split (95 tokens/s) by cross-tier coordination, and relay (96 tokens/s) by orbital forwarding. PipeSD (113 tokens/s) exploits terrestrial speculation; SpaceMoE (145 tokens/s) exploits parallel experts. SAGE-SD (193 tokens/s) leads SpaceMoE by 33.1\% through nearby drafting, compressed states, and selective verification.

Cloud (81--92 tokens/s), split (95--111 tokens/s), and PipeSD (113--133 tokens/s) are not directly thermally constrained; their fluctuations reflect queuing. Greater pre-threshold accelerator activity initially improves satellite-assisted throughput, while scheduling variations explain minor declines: onboard-only peaks at 73 tokens/s, relay at 99 tokens/s, SpaceMoE at 154 tokens/s, and SAGE-SD at 222 tokens/s (70\%). Beyond 80\%, thermal controls restrict onboard decoding (48 tokens/s), relay processing (75 tokens/s), and parallel experts (108 tokens/s) at 100\%. SAGE-SD retains 136 tokens/s by shifting verification to aerial/terrestrial nodes, outperforming PipeSD (116 tokens/s) by 17.2\%. Thus, adaptive placement balances orbital acceleration against thermal limits.

\section{Enabling Technologies and Open Challenges}

\subsection{Solar-Powered Space-Grade AI Hardware and Models}

Space computing requires AI platforms that satisfy stringent size, power, radiation, and thermal constraints. Emerging hardware, such as NVIDIA's solar-powered Space-1 Vera Rubin module\footnote{https://investor.nvidia.com/news/press-release-details/2026/NVIDIA-Launches-Space-Computing-Rocketing-AI-Into-Orbit/}, achieve high-performance orbital AI acceleration, while the SpaceX's Starmind project\footnote{https://www.barrons.com/articles/spacex-stock-price-satellite-deorbit-ai-0b1e8869} demonstrates near-continuous solar-energy harvesting for large-scale in-orbit computing. In terms of AI models, efficient model quantization and compression techniques, as well as adaptive inference schemes need to be developed. The key challenges to be studied are jointly balancing model capability, hardware capacity, harvested solar energy availability, and thermal dissipation.

\subsection{Surging AI-Driven Uplink Traffic}

Offloading Earth AI workloads to space may significantly increase
satellite uplink traffic, while NTN uplinks have limited bandwidth
and link budgets. For example, an eight-token batch with a
4096-dimensional hidden state requires about 65.5 kB in FP16,
but only 16.4 kB after 4-bit quantization. At an illustrative
5 Mbps user uplink within a 5-MHz NTN channel, the corresponding
transmission time is reduced from about 105 ms to 26 ms.
State sparsification and incremental KV updates can further reduce
this payload, which is particularly important when low draft
confidence triggers correction or fallback traffic. Therefore,
space computing should jointly optimize what inference states are
uploaded, their compression level, and when orbital verification
is invoked.

\subsection{Networked AI Service Interfaces}

Future satellite networks should expose computing, storage, model, cache, and energy states via standardized interfaces. Satellites should advertise AI functions, availability windows, and service quality. Common interfaces should support compute discovery, model registration, task submission, service-level negotiation, and cross-domain accounting across terrestrial, aerial, and orbital operators. They must be interoperable, secure, and lightweight for collaborative inference in dynamic satellite environments.

\subsection{Autonomous and Trustworthy Space Orchestration}

Large-scale space computing cannot rely on static scheduling. Adaptive orchestration must consider visibility windows, inter-satellite routes, gateway congestion, onboard queues, energy states, and service priorities. Agentic AI can support resource negotiation, failure recovery, and mission-aware adaptation. Such controllers must remain explainable, verifiable, and bounded by guardrails to avoid wasting orbital resources or delaying safety-critical services.

\section{Conclusion}

This article introduced space computing to support the surging demand for large AI model inference in future networks. We presented SAGE-SD, a space-air-ground elastic speculative decoding framework for collaborative large AI model inference. By integrating terrestrial clouds, aerial nodes, and compute-enabled satellites, SAGE-SD treats orbital platforms as elastic AI infrastructure rather than passive relays. The proposed design combines task profiling, orbit-aware resource prediction, token-level pipelining, compressed state transmission, in-orbit verification, and adaptive policy feedback. Simulation results show that SAGE-SD reduces TTFT and TPOT while increasing aggregate token throughput under long-output inference and varying orbital availability. Space-centric intelligence requires solar-powered space-grade hardware, efficient AI models, standardized networked-AI interfaces, autonomous orchestration, and trustworthy cross-domain inference.

\section*{Author Information}
\textbf{Zifan Sha} (Member, IEEE) is currently pursuing the Ph.D. degree in information and communication engineering at Xidian University, China. His research interests include  6G network, and AI for communications.

\textbf{Changle Li} (Senior Member, IEEE)  is a Professor with the State Key Laboratory of Integrated Services Networks, Xidian University. His research interests include intelligent transportation systems, and vehicular networks.

\textbf{Mahdi Boloursaz Mashhadi} (Senior Member, IEEE) is a Lecturer with the 5G/6GIC, University of Surrey, U.K. His research interests include AI/ML for wireless communications, and generative AI for telecommunications.

\textbf{Kaibin Huang} (Fellow, IEEE) is a Professor at the Department of Electrical and Electronic Engineering, The University of Hong Kong. His research interests include mobile edge computing, edge AI, and 6G systems.

\textbf{Rahim Tafazolli} (Fellow, IEEE) is a Regius Professor of electronic engineering, a Professor of mobile and satellite communications, and the Founder and Director of 5G/6GIC, University of Surrey, U.K.

\balance
\end{document}